\pdfoutput=1

\documentclass[10pt,twocolumn,letterpaper]{article}

\usepackage[pagenumbers]{cvpr}

\usepackage{float}
\usepackage{tabularx}
\usepackage{array}
\usepackage{colortbl}
\usepackage{multirow}
\usepackage{cuted}
\newcolumntype{C}{>{\centering\arraybackslash}X}
\definecolor{ours}{RGB}{230,242,255}
\definecolor{sotaC}{RGB}{11,107,45}
\definecolor{sndC}{RGB}{224,138,52}

\usepackage{fontawesome5}
\usepackage{xcolor}

\newcommand{\greenleaf}{\textcolor{green!65!black}{\faLeaf}}

\definecolor{cvprblue}{rgb}{0.21,0.49,0.74}
\usepackage[pagebackref,breaklinks,colorlinks,allcolors=cvprblue]{hyperref}

\def\confName{CVPR}
\def\confYear{2027}

\title{\greenleaf~EcoLGS: Economical Language Gaussian Splatting for \\ 3D Semantic Understanding}

\author{
{\normalsize
Mengjiao Ma$^{1}$ \hspace{0.45em}
Deheng Zhang$^{1}$ \hspace{0.45em}
Xiaoye Wang$^{1,2}$ \hspace{0.45em}
Runyi Yang$^{1}$ \hspace{0.45em}
Lei Sun$^{1,\dagger}$ \hspace{0.45em}
Luc Van Gool$^{1}$ \hspace{0.45em}
Danda Pani Paudel$^{1}$} \\
{\small $^{1}$INSAIT, Sofia University ``St.~Kliment Ohridski'' \hspace{0.8em} $^{2}$National University of Singapore \hspace{0.8em} $^{\dagger}$Corresponding author}
}

\begin{document}
\maketitle

\begin{strip}
  \vspace{-3.5em}
  \centering
  \includegraphics[width=\textwidth]{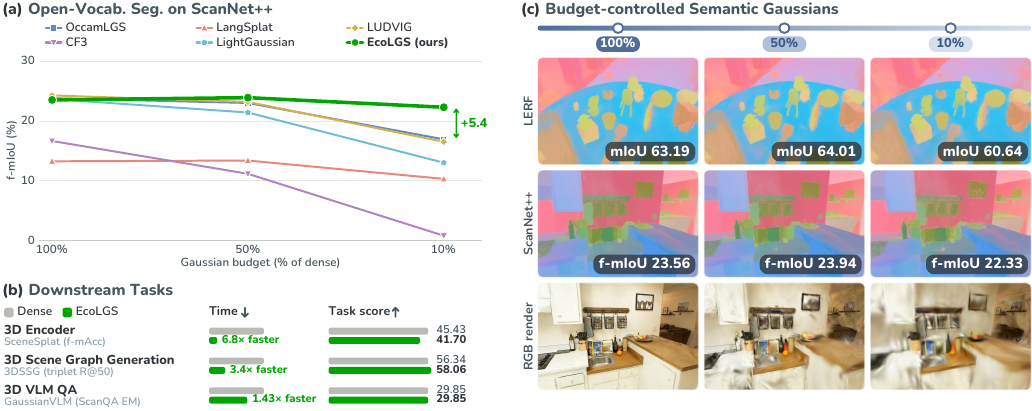}
  \begin{minipage}{0.96\textwidth}
    \captionsetup{
      justification=justified,
      singlelinecheck=false
    }
    \captionof{figure}{\textbf{Overview of \greenleaf~EcoLGS.}~\textbf{(a)~Open-Vocabulary Segment on ScanNet++.} Across reduced budgets, EcoLGS stays robust in performance and leads by 5.4 f-mIoU at 10\% budget. \textbf{(b) Downstream Tasks.} EcoLGS serves a 3D GS encoder, 3D scene graph generation, and 3D VLM question answering. It keeps task scores close to the dense representation while running 1.43--6.8$\times$ faster. \textbf{(c)~Budget-controlled Semantic Gaussians.} Semantic performance at 100\%, 50\%, and 10\% of the Gaussians. The feature PCA on LERF and ScanNet++ stays consistent as the budget shrinks.}
    \label{fig:teaser}
  \end{minipage}
\end{strip}

\begin{abstract}

Language Gaussian Splatting (LGS) enables open-vocabulary interaction with 3D scenes, but assigning high-dimensional semantic features to large scene Gaussians requires substantial storage and computational costs. A straightforward solution is to compress the RGB Gaussian representation before constructing the semantic fields. However, naive subsampling degrades semantic performance, while rendering-based compression remains costly. We introduce EcoLGS, which represents the dense Gaussian Splatting as a sparse semantic field. EcoLGS has three stages: Importance Sampling, Position-Fixed Geometry Refinement, and Feature Lifting. Given a controlled budget, Importance Sampling ranks the dense Gaussians by a deterministic score of their native Gaussian attributes and keeps the top $M$. Position-Fixed Geometry Refinement then optimizes their scales, rotations, opacities, and colors with a photometric loss, so that the few retained Gaussians cover the whole scene space.~Finally, training-free multi-view lifting assigns a language feature to each Gaussian. Experiments demonstrate that EcoLGS achieves state-of-the-art 2D and 3D open-vocabulary understanding under tight Gaussian budgets, maintaining performance comparable to dense representations while requiring \textbf{10\(\times\) less }budget. Beyond open-vocabulary understanding, EcoLGS enables efficient scene-level relational understanding by preserving rich semantic information with far fewer Gaussians, supporting applications such as 3D scene graph generation, GaussianVLM reasoning, and feed-forward 3DGS encoding in complex environments. Our source code will be publicly available.

\end{abstract}

\vspace{-1em}
\section{Introduction}

Language Gaussian Splatting (LGS) extends 3D Gaussian Splatting (3DGS)~\cite{kerbl3Dgaussians} with language-aligned features, enabling open-vocabulary interaction with 3D scenes~\cite{qin2024langsplat,li2025scenesplat,ma2026scenesplat++,li2025chorus}. By associating semantic information with Gaussian primitives, LGS supports language-driven object localization and semantic segmentation beyond predefined categories.~However, existing methods typically rely on dense Gaussian representations containing millions of primitives per scene.~Assigning high-dimensional language features to these Gaussians introduces substantial storage and computational overhead, limiting the scalability of LGS to larger environments and more complex downstream applications. ~Reducing the Gaussian budget while preserving semantic performance is therefore essential for efficient language-based 3D scene understanding.~A straightforward approach is to reduce the Gaussian units used in RGB-supervised LGS methods~\cite{fan2024lightgaussian,lee2025cf3}.~However, as illustrated in Fig.~\ref{fig:teaser}(a), $\spadesuit$ existing LGS methods exhibit substantial performance degradation as the Gaussian budget decreases. This suggests that the choice of retained Gaussians is critical to preserving semantic information. Yet selecting informative Gaussians alone is insufficient. Each Gaussian in the original dense representation is optimized jointly with its neighbors to explain the observed scene. Removing a large fraction of Gaussians disrupts their view-consistency contribution, $\clubsuit$ leaving holes and discontinuities in the sparse representation, as shown in Fig.~\ref{fig:teaser} (c) degraded rendered RGB.

\begin{figure}[t]
    \centering
    \includegraphics[width=\columnwidth]{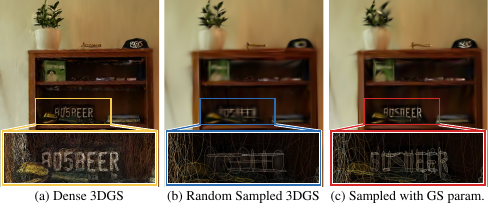}
    \vspace{-0.5cm}
    \caption{\textbf{Sampling with GS param.\ preserves fine semantic detail. The plate on the shelf with text ''805BEE''.}}
    \label{fig:intuition}
    \vspace{-1.8em}
\end{figure}

This raises a practical question: \emph{How to select the right few Gaussians?} To investigate this question, we benchmark how open-vocabulary understanding changes under controlled Gaussian budgets. The observation in Fig.~\ref{fig:intuition} suggests that semantic utility is unevenly distributed across Gaussian primitives, and selecting Gaussians using their native attributes preserves more detailed semantic information faithfully than random subsampling.

In this work, we propose \textbf{EcoLGS}, a framework to represent the dense Gaussian Splatting as a sparse semantic field. EcoLGS constructs a compact semantic field through three complementary stages. First, $\spadesuit$ \emph{ Importance Sampling} selects the top-\(M\) Gaussians using a deterministic score derived from their native attributes. Next, $\clubsuit$ \emph{Position-fixed Geometry Refinement} adjusts their scales, rotations, opacities, and colors with brisk photometric supervision, improving scene coverage while keeping Gaussian positions and the budget fixed. Finally, multi-view semantic predictions are integrated into the refined Gaussians without additional semantic training.

We evaluate EcoLGS on 2D and 3D open-vocabulary scene understanding benchmarks across different Gaussian budgets. As shown in Fig.~\ref{fig:teaser}(a), EcoLGS exhibits substantially greater robustness to budget reduction than existing LGS methods, maintaining performance comparable to dense representations even under aggressive sparsification. Our approach achieves state-of-the-art performance in the low-budget regime while requiring $7.8$--$9.7\times$ less storage than dense Gaussian representations. Beyond open-vocabulary understanding, we further investigate the applicability of compact Gaussian representations to relational scene understanding. Experiments on scene graph generation demonstrate that substantially fewer Gaussians can preserve the information needed to identify objects and their relationships, with 3.4× faster inference time. We also examine EcoLGS with feed-forward 3DGS encoders~\cite{li2025chorus} and 3D-VLM~\cite{halacheva2025gaussianvlm,halacheva2026p3vlm,soselia2026sparsetalk}. These applications, as shown in Fig.~\ref{fig:teaser}(b) extend the utility of compact LGS beyond local semantic predictions toward more efficient processing of large and complex scenes. Our contributions are summarized as follows:

\begin{itemize}
\item \textbf{EcoLGS.} We propose EcoLGS, a framework that turns a dense Gaussian Splatting scene into a sparse semantic field at any controlled budget, making Language Gaussian Splatting robust to limited budget.

\item \textbf{Importance Sampling and Position-Fixed Geometry Refinement.} We design an importance score to select representative Gaussians using their native attributes, and geometry refinement to improve scene coverage without increasing budget.

\item \textbf{Benchmark and Applications.} On ScanNet++~\cite{yeshwanth2023scannet++}, ScanNet200~\cite{dai2017scannet}, and LERF~\cite{kerr2023lerf} we systematically benchmark methods on 2D and 3D open-vocabulary tasks under controlled Gaussian budgets. EcoLGS achieves state-of-the-art low-budget performance while maintaining accuracy comparable to dense representations with $7.8$--$9.7\times$ less storage. We further apply EcoLGS to scene-level relational understanding tasks, including scene graph generation, 3D-VLM, and feed-forward 3DGS encoding.

\end{itemize}

\section{Related Work}

\subsection{3DGS Compression for Novel View Synthesis}
\label{sec:related_compact_gs}

3D Gaussian Splatting (3DGS)~\cite{kerbl3Dgaussians}, alongside subsequent rasterization and reconstruction advances~\cite{yu2024mipsplatting,huang20242dgs,yu2024gof,moenne20243dgrt,zhang2026conegaussianantialiasedgaussianraytracing}, enables high-quality novel-view synthesis through differentiable rasterization, but reconstructed scenes often contain millions of primitives. Existing compression methods reduce attribute storage through quantization, entropy coding, and parameter sharing~\cite{bagdasarian2025zip,lee2024compact,niedermayr2024compressed,papantonakis2024reducing,yang2024spectrally,wang2024contextgs,morgenstern2024compact,lee2025compression,wang2024end,chen2024hac,girish2024eagles,navaneet2024compgs,liu2024compgs,martin2026structured}, or reduce primitive count through pruning and optimization~\cite{fan2024lightgaussian,fang2024mini,mallick2024taming,hanson2025pup,hanson2025speedy,liu2025maskgaussian,zhang2025gaussianspa}. Scaffold-GS organizes primitives around sparse anchors~\cite{lu2024scaffold}, while 3DGS-MCMC offers an alternative optimization framework with explicit control over Gaussian count~\cite{kheradmand2024mcmc}. Recent feed-forward methods further integrate budget control into reconstruction: EcoSplat predicts Gaussian representations at a target primitive count~\cite{park2026ecosplat}; BudgetSplat and RLSplat learn budget-aware selection or allocation during feed-forward reconstruction~\cite{hu2026budgetsplat,kim2026rlsplat}. These approaches primarily target photometric quality, rendering efficiency, or reconstruction cost. EcoLGS instead starts from an existing dense 3DGS and selects a compact support for open-vocabulary scene understanding, without training a new reconstruction network.

\subsection{Language Gaussian Splatting}
\label{sec:related_lgs}

Language Gaussian Splatting (LGS) builds on vision-language features~\cite{radford2021clip} and associates Gaussian primitives with language-aligned features for open-vocabulary localization and segmentation~\cite{qin2024langsplat,wu2024opengaussian,li2025instancegaussian,xie2026relags,ye2024gaussiangrouping,zhou2024feature3dgs,yang2026langstreet}. Training-free lifting provides an alternative to per-scene feature optimization~\cite{cheng2024occam,marrie2025ludvig}. Its memory overhead has motivated feature compression through auto-encoding, quantization, codebooks, and sparse coefficients~\cite{shi2024language,qu2024goi,junseong2025drsplat,li2025langsplatv2,budimir2026scoup,tian2025ccllgs,li2026opengaff}. Visibility-aware aggregation in VALA and language-guided attention in GALA refine multi-view semantic alignment~\cite{wang2026vala,alegret2026gala}, whereas SuperGSeg and DF-3DGS optimize sparse semantic structures per scene and FLEG predicts them feed-forward~\cite{liang2026supergseg,dai2025df3dgs,tian2025fleg}. Most directly related, ClunoGS jointly optimizes semantics-aware Gaussian sparsification and vector quantization to compress language Gaussian fields~\cite{xu2026clunogs}. Unlike ClunoGS's semantics-aware joint optimization, EcoLGS achieves budget-controlled sparsification using only native Gaussian attributes, without semantic supervision. 

\section{EcoLGS}
\label{sec:method}

\subsection{Preliminary}
\label{sec:clgs}

\paragraph{3D Gaussian Splatting.}
3D Gaussian Splatting (3DGS)~\cite{kerbl3Dgaussians} represents a scene as a set of anisotropic Gaussian primitives
\begin{equation}
    \mathcal{G}
    =
    \{g_i\}_{i=1}^{N},
    \quad
    g_i =
    \{\boldsymbol{\mu}_i, \boldsymbol{\Sigma}_i, \alpha_i, \boldsymbol{\beta}_i\},
\end{equation}
where $\boldsymbol{\mu}_i$, $\boldsymbol{\Sigma}_i$, $\alpha_i$, and $\boldsymbol{\beta}_i$ denote the Gaussian center, covariance, activated opacity, and spherical-harmonic (SH) color coefficients, respectively. Given a viewing direction $\mathbf{d}$, these coefficients evaluate to an RGB color $\mathbf{c}_i(\mathbf{d})$. Given a camera view, 3DGS projects Gaussians to the image plane and renders them by visibility-aware alpha compositing.

\noindent\textbf{Language Gaussian Splatting.}
Language Gaussian Splatting (LGS) augments each Gaussian with a language-aligned feature $\mathbf{f}_i \in \mathbb{R}^{D}$, enabling open-vocabulary segmentation in reconstructed scenes. The language-augmented scene is
\begin{equation}
    \mathcal{G}^{L}
    =
    \{
    \boldsymbol{\mu}_i,
    \boldsymbol{\Sigma}_i,
    \alpha_i,
    \boldsymbol{\beta}_i,
    \mathbf{f}_i
    \}_{i=1}^{N}.
\end{equation}
RGB is rendered through standard Gaussian alpha compositing, and the same compositing weights are used to aggregate language features. For each pixel $\mathbf{p}$, the rendered language feature is computed as

\begin{equation}
\mathbf{F}(\mathbf{p}) =
\frac{\sum_i w_i(\mathbf{p}),\mathbf{f}_i}
{\sum_i w_i(\mathbf{p})+\epsilon},
\label{eq:rgb_language_rendering}
\end{equation}

where $w_i(\mathbf{p})$ denotes the standard alpha-compositing weight. Given a text query $q$, open-vocabulary relevance is computed through cosine similarity between the rendered language feature and the text embedding $\mathbf{t}_q$:

\begin{equation}
s(\mathbf{p},q)=\cos\left(\mathbf{F}(\mathbf{p}),\mathbf{t}_q\right).
\label{eq:query_similarity}
\end{equation}

\subsection{Method Overview}

A direct LGS representation is expensive because it assigns a language feature to every Gaussian. Budget-controlled Semantic Gaussian Splatting therefore reduces the number of language-carrying Gaussians instead of densely attaching semantic features to the full RGB Gaussian set. This is defined as
\begin{equation}
    \widetilde{\mathcal{G}}^{L}
    =
    \left\{
    \boldsymbol{\mu}_i,
    \boldsymbol{\Sigma}_i,
    \alpha_i,
    \boldsymbol{\beta}_i,
    \mathbf{f}_i
    \right\}_{i=1}^{M},
    \quad
    M \ll N,
\end{equation}
where $M$ denotes the number of compact language Gaussians. We study this problem as a sparse semantic adaptation problem: given a fixed budget $M$, the goal is to construct compact Gaussian support that keeps open-vocabulary grounding utility.

\begin{figure*}[t]
    \centering
    \includegraphics[width=\textwidth]{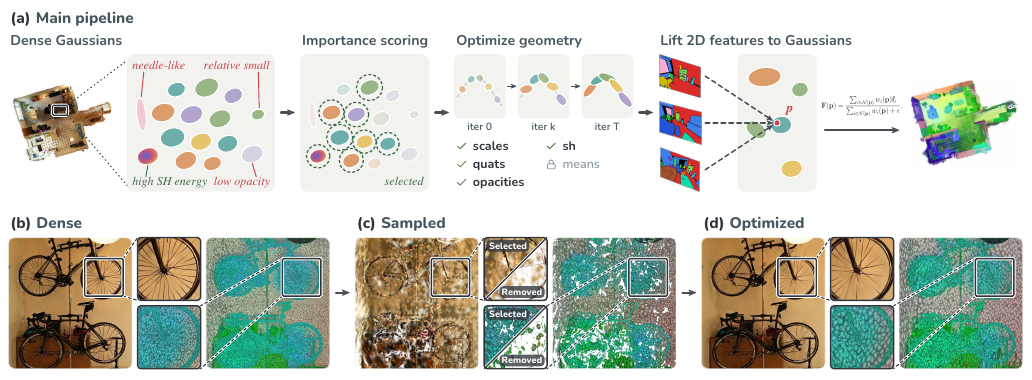}
    \caption{\textbf{EcoLGS pipeline.} Dense RGB Gaussians are scored using opacity, shape, relative local support, and view-dependent higher-order SH energy. A single global ranking retains the exact top-$M$ candidates. Their means are frozen while scales, rotations, opacities, and SH are refined through RGB rasterization at fixed population, followed by unchanged training-free OccamLGS feature lifting.}
    \label{fig:pipline}
\end{figure*}

As presented in Fig.~\ref{fig:pipline}(a), EcoLGS is a pipeline that starts from a trained dense 3DGS. First, it scores every Gaussian by opacity, shape, relative local support, and higher-order SH energy, and globally samples exactly the top-$M$ Gaussians (Sec.~\ref{sec:fruglags_method}). Second, it keeps the positions of the selected Gaussians fixed and refines their geometry through RGB rendering, closing the coverage gaps left by the removed Gaussians (Sec.~\ref{sec:geometry_refinement}). Finally, it assigns language features to the selected Gaussians with the training-free multi-view lifting of OccamLGS~\cite{cheng2024occam}, yielding a budget-controlled language Gaussian scene.

\subsection{Importance Sampling}
\label{sec:fruglags_method}

Our key insight for semantic Gaussian compression is to select Gaussians that provide reliable geometric support that contribute to high quality 3D semantic, and encode informative multi-view appearance, while preferentially removing high-frequency primitives. Guided by this insight, EcoLGS combines opacity, shape, relative local scale, and higher-order SH energy into an importance score and globally filters the top-$M$ Gaussians.

\noindent\textbf{Geometric support.}
Not all Gaussians in a dense reconstruction provide equally useful geometric support for semantic understanding. Some Gaussians produced during densification may adopt needle-like or very small shapes to fit local residuals rather than stable scene structure. Such thin-structure is important for rendering, but less essential for semantic understanding. We therefore downweight needle-like and small-scale Gaussians. For Gaussian $i$, let $\boldsymbol{\mu}_i$ denote its center, $\alpha_i$ its opacity, and $s_{i,1}\geq s_{i,2}\geq s_{i,3}$ its sorted scales.
We define its relative local scale $u_i$ and needle-like anisotropy $n_i$ as
\begin{align}
    d_i &=
    \frac{1}{K_{\mathrm{nn}}}
    \sum_{j\in\mathcal{N}_{K_{\mathrm{nn}}}(i)}
    \|\boldsymbol{\mu}_i-\boldsymbol{\mu}_j\|_2,
    \nonumber\\
    u_i &=
    \frac{(s_{i,1}s_{i,2}s_{i,3})^{1/3}}{d_i+\epsilon},
    \qquad
    n_i =
    \frac{s_{i,1}-s_{i,2}}{s_{i,1}+\epsilon}.
    \label{eq:EcoLGS_descriptors}
\end{align}
Here, $d_i$ is the average distance to the $K_{\mathrm{nn}}$ nearest Gaussian centers.
A small $u_i$ indicates a Gaussian that is small relative to its neighborhood, while a large $n_i$ indicates a needle-like shape.
We treat these properties as signals of potentially unstable geometric support, rather than filtering Gaussians by absolute size alone.

\definecolor{bestC}{RGB}{255,204,204}
\definecolor{secondC}{RGB}{255,229,204}
\providecommand{\cellbest}[1]{\cellcolor{bestC}\textbf{#1}}
\providecommand{\cellsnd}[1]{\cellcolor{secondC}#1}
\providecommand{\ranklegend}{\colorbox{bestC}{\textbf{Best}} and \colorbox{secondC}{second best} per column.}
\begin{table*}[!t]
\centering
\caption{\textbf{3D and 2D open-vocabulary segmentation on ScanNet++ and ScanNet200.}
3D entries report foreground(excluding wall, ceiling, floor class) mAc, foreground mIoU and 2D entries report mAcc / mIoU. The budget columns correspond to 10\%, 50\% and 100\% budget of Gaussians. \ranklegend}
\label{tab:main_3d}
\setlength{\tabcolsep}{3.2pt}
\resizebox{\textwidth}{!}{%
\begin{tabular}{ll|cc|cc|cc|cc|cc|cc}
\toprule
& & \multicolumn{6}{c|}{3D: f-mAcc / f-mIoU (\%) $\uparrow$}
& \multicolumn{6}{c}{2D: mAcc / mIoU (\%) $\uparrow$} \\
& \textit{Budget} & \multicolumn{2}{c|}{10\%} & \multicolumn{2}{c|}{50\%} & \multicolumn{2}{c|}{100\%} & \multicolumn{2}{c|}{10\%} & \multicolumn{2}{c|}{50\%} & \multicolumn{2}{c}{100\%} \\
Dataset & Method & mAcc & mIoU & mAcc & mIoU & mAcc & mIoU & mAcc & mIoU & mAcc & mIoU & mAcc & mIoU \\
\midrule
\multirow{9}{*}{\emph{ScanNet++}~\cite{yeshwanth2023scannet++}}
& OccamLGS~\cite{cheng2024occam}
& 27.50 & \cellsnd{16.96} & 39.27 & 23.05 & \cellsnd{41.63} & 23.84 & 21.32 & 11.77 & 36.20 & 20.19 & \cellsnd{40.59} & 22.34 \\

& CF3~\cite{lee2025cf3}
& 3.56 & 0.82 & 15.87 & 11.19 & 25.94 & 16.68 & 2.81 & 1.67 & 17.83 & 11.46 & 27.22 & 16.75 \\

& LangSplat~\cite{qin2024langsplat}
& 19.31 & 10.34 & 24.07 & 13.41 & 22.90 & 13.28 & 13.49 & 7.02 & 22.72 & 12.32 & 24.55 & 13.46 \\

& LUDVIG~\cite{marrie2025ludvig}
& 27.43 & 16.55 & 39.56 & 23.23 & 41.49 & \cellbest{24.31} & 20.38 & 11.22 & 36.96 & 20.52 & 40.47 & \cellsnd{22.48} \\

& Dr.~Splat~\cite{junseong2025drsplat}
& 26.28 & 16.51 & 36.51 & 21.66 & 38.17 & 22.01 & 19.91 & 11.19 & 33.34 & 18.36 & 37.13 & 20.11 \\

& VALA~\cite{wang2026vala}
& 27.37 & 16.03 & 40.28 & 23.07 & \cellbest{42.33} & 23.89 & 18.71 & 10.25 & 36.34 & 19.90 & \cellbest{41.33} & \cellbest{22.77} \\

& LightGaussian~\cite{fan2024lightgaussian}
& 21.29 & 13.05 & 35.99 & 21.45 & 41.35 & 23.71 & 24.37 & 14.72 & 37.65 & 21.43 & 40.51 & 22.14 \\

& PUP 3D-GS~\cite{hanson2025pup}
& \cellsnd{29.43} & 16.78 & \cellsnd{40.78} & \cellsnd{23.76} & 41.18 & \cellsnd{24.03} & \cellsnd{25.29} & \cellsnd{15.32} & \cellsnd{39.22} & \cellsnd{21.77} & 40.56 & 22.11 \\

\cmidrule(lr){2-14}

& \textbf{Ours}
& \cellbest{37.70} & \cellbest{22.33} & \cellbest{41.83} & \cellbest{23.94} & 41.58 & 23.56 & \cellbest{39.11} & \cellbest{22.57} & \cellbest{40.70} & \cellbest{22.65} & 40.56 & 22.26 \\
\midrule
\multirow{9}{*}{\emph{ScanNet200}~\cite{dai2017scannet}}
& OccamLGS~\cite{cheng2024occam}
& 31.17 & 21.17 & 33.29 & 24.53 & 36.36 & 27.08 & 33.92 & 23.60 & 35.47 & 26.76 & 38.43 & 29.27 \\

& CF3~\cite{lee2025cf3}
& 1.69 & 0.62 & 22.26 & 13.34 & 29.22 & 22.21 & 2.80 & 1.46 & 23.88 & 15.82 & 30.79 & 24.34 \\

& LangSplat~\cite{qin2024langsplat}
& 17.08 & 10.44 & 19.96 & 11.85 & 19.99 & 11.11 & 19.45 & 13.27 & 22.32 & 14.95 & 22.08 & 13.86 \\

& LUDVIG~\cite{marrie2025ludvig}
& 30.87 & 21.36 & 34.09 & 25.28 & \cellsnd{36.88} & \cellsnd{27.37} & 33.51 & 23.83 & 36.09 & 27.34 & \cellsnd{38.76} & 29.48 \\

& Dr.~Splat~\cite{junseong2025drsplat}
& 27.83 & 20.37 & 32.00 & 24.55 & 33.87 & 25.78 & 30.23 & 22.64 & 33.63 & 26.25 & 35.54 & 26.78 \\

& VALA~\cite{wang2026vala}
& 25.96 & 18.64 & 34.89 & 25.83 & 35.92 & 26.37 & 29.05 & 21.87 & 37.06 & 27.72 & 38.05 & 27.86 \\

& LightGaussian~\cite{fan2024lightgaussian}
& 31.45 & 24.22 & 34.70 & 27.00 & 36.36 & 27.33 & 32.88 & 26.16 & 36.33 & 28.89 & 38.43 & \cellsnd{29.49} \\

& PUP 3D-GS~\cite{hanson2025pup}
& \cellsnd{35.17} & \cellbest{26.78} & \cellbest{36.91} & \cellsnd{27.16} & 36.36 & 27.33 & \cellsnd{36.43} & \cellsnd{28.57} & \cellbest{38.79} & \cellsnd{29.30} & 38.43 & \cellsnd{29.49} \\

\cmidrule(lr){2-14}

& \textbf{Ours}
& \cellbest{35.30} & \cellsnd{26.28} & \cellsnd{36.82} & \cellbest{27.51} & \cellbest{36.92} & \cellbest{27.42} & \cellbest{37.31} & \cellbest{28.68} & \cellsnd{38.57} & \cellbest{29.70} & \cellbest{38.88} & \cellbest{29.60} \\
\bottomrule
\end{tabular}
}
\end{table*}

\noindent\textbf{Multi-view appearance information.}
Geometric descriptors alone do not capture the view-dependent appearance encoded by each Gaussian.
Learned jointly from multiple views, spherical harmonic (SH) coefficients encode appearance across viewing directions within a single Gaussian.
We use higher-order SH energy as a proxy for this multi-view appearance information:
\begin{equation}
    h_i =
    \log\!\left(
    1+\sum_{b=1}^{15}
    \|\boldsymbol{\beta}_{i,b}\|_2^2
    \right),
    \label{eq:EcoLGS_sh_energy}
\end{equation}
where $\boldsymbol{\beta}_{i,b}\in\mathbb{R}^{3}$ is the RGB coefficient of the $b$-th non-constant SH basis.
Higher energy indicates stronger color variation across viewpoints, which is less well represented by a single view-independent color.
Favoring these Gaussians aims to preserve view-conditioned appearance under a tight budget. The appearance cue complements the geometric descriptors.

\noindent\textbf{Importance scoring and exact-budget selection.}
Opacity provides a complementary proxy for 3DGS rendering contribution. We combine it with the geometric and appearance descriptors using their within-scene percentile ranks $r(\cdot)\in[0,1]$.
With $\phi(z)=0.05+0.95z$ to avoid zero-valued factors, the importance score is
\begin{equation}
    I_i =
    \phi(r(\alpha_i))^{0.5}
    \phi(1-r(n_i))
    \phi(r(h_i))^{0.5}
    \phi(r(u_i))^{0.5}.
    \label{eq:fruglags_importance}
\end{equation}
The score downweights needle-like, relatively small, or low-opacity Gaussians, while favoring those with stronger view-dependent appearance. For a target budget $M<N_d$, where $N_d$ is the dense Gaussian count, we select the top-$M$ Gaussians through a single global ranking without regional quotas.
Here, \emph{importance sampling} refers to deterministic selection rather than probabilistic sampling.
The selected Gaussians are then refined with RGB supervision while keeping their centers and population fixed.

\subsection{Position-fixed Geometry Refinement}
\label{sec:geometry_refinement}
Subsampling dense Gaussians creates gaps in surface coverage (Fig.~\ref{fig:pipline}(c)). We refine the retained support using RGB supervision, whose appearance and boundary cues provide finer spatial guidance than semantically smooth language features. Keeping Gaussian means fixed, we optimize scales, rotations, spherical-harmonic colors, and opacities through differentiable photometric rasterization. Scale and rotation updates adapt Gaussian coverage, while color and opacity updates adjust their rendering contributions. The refined representation retains exactly $M$ Gaussians, without densification, pruning, relocation, or noise injection, and provides geometric support for subsequent language-feature assignment.
\newline\textbf{Training-free language-feature lifting.}
After fixed-support RGB optimization, we apply the unchanged significance-weighted multi-view lifting procedure of OccamLGS~\cite{cheng2024occam} to assign one normalized language feature to each Gaussian, without per-scene language-feature optimization.

\definecolor{bestC}{RGB}{255,204,204}
\definecolor{secondC}{RGB}{255,229,204}
\providecommand{\cellbest}[1]{\cellcolor{bestC}\textbf{#1}}
\providecommand{\cellsnd}[1]{\cellcolor{secondC}#1}
\providecommand{\ranklegend}{\colorbox{bestC}{\textbf{Best}} and \colorbox{secondC}{second best} per column.}
\definecolor{dropC}{RGB}{40,90,170}
\providecommand{\lgsdrop}[1]{\textsubscript{\textcolor{dropC}{$\downarrow$#1}}}
\providecommand{\lgsgain}[1]{\textsubscript{\textcolor{dropC}{$\uparrow$\textbf{#1}}}}
\providecommand{\lgsdropmin}[1]{\textsubscript{\textcolor{dropC}{$\downarrow$\textbf{#1}}}}
\begin{table*}[!t]
\centering
\caption{\textbf{2D open-vocabulary segmentation on LERF-OVS.}
Entries report localization Acc. / segmentation mIoU under the LERF-OVS protocol, with the
same SigLIP2~\cite{tschannen2025siglip2} features for all methods on VGGT-$\Omega$~\cite{wang2026vggtomega} geometry. The per-scene columns
correspond to a 10\% budget of Gaussians.\ranklegend}
\label{tab:lerf_omega_2d}
\small
\setlength{\tabcolsep}{3.2pt}
\begin{tabularx}{\textwidth}{l|CC|CC|CC|CC|cccc}
\toprule
& \multicolumn{8}{c|}{Per scene, 10\% budget: Acc\,/\,mIoU (\%) $\uparrow$} & \multicolumn{4}{c}{Average (4 scenes)} \\
& \multicolumn{2}{c|}{\textit{figurines}} & \multicolumn{2}{c|}{\textit{ramen}} & \multicolumn{2}{c|}{\textit{teatime}} & \multicolumn{2}{c|}{\textit{waldo kitchen}} & \multicolumn{2}{c}{Acc} & \multicolumn{2}{c}{mIoU} \\
Method & Acc & mIoU & Acc & mIoU & Acc & mIoU & Acc & mIoU & 10\% & \textcolor{gray}{100\%} & 10\% & \textcolor{gray}{100\%} \\
\midrule
OccamLGS~\cite{cheng2024occam}
& 76.79 & 34.97 & 63.38 & 38.60 & 86.44 & 52.44 & \cellsnd{72.73} & 48.65 & 74.84\lgsdrop{6.44} & \textcolor{gray}{81.28} & 43.67\lgsdrop{15.81} & \textcolor{gray}{59.48} \\
CF3~\cite{lee2025cf3}
& 7.14 & 3.17 & 22.54 & 13.97 & 50.85 & 33.00 & 27.27 & 14.21 & 26.95\lgsdrop{54.32} & \textcolor{gray}{81.27} & 16.09\lgsdrop{39.96} & \textcolor{gray}{56.05} \\
LangSplat~\cite{qin2024langsplat}
& 64.29 & 25.72 & 64.79 & 26.08 & 74.58 & 34.14 & 63.64 & 19.79 & 66.83\lgsdrop{7.73} & \textcolor{gray}{74.56} & 26.43\lgsdrop{23.05} & \textcolor{gray}{49.48} \\
LUDVIG~\cite{marrie2025ludvig}
& 53.57 & 16.29 & \cellbest{67.61} & 19.27 & \cellbest{91.53} & 34.38 & 59.09 & 18.51 & 67.95\lgsdrop{15.92} & \textcolor{gray}{83.87} & 22.11\lgsdrop{12.10} & \textcolor{gray}{34.21} \\
Dr.~Splat~\cite{junseong2025drsplat}
& 78.57 & 35.09 & \cellbest{67.61} & 38.00 & 88.14 & 52.36 & \cellsnd{72.73} & 46.68 & 76.76\lgsdrop{5.49} & \textcolor{gray}{82.25} & 43.03\lgsdrop{15.38} & \textcolor{gray}{58.41} \\
VALA~\cite{wang2026vala}
& 62.50 & 27.94 & 61.97 & 36.77 & 84.75 & 47.16 & 63.64 & 41.43 & 68.22\lgsdrop{11.43} & \textcolor{gray}{79.65} & 38.33\lgsdrop{17.82} & \textcolor{gray}{56.15} \\
LightGaussian~\cite{fan2024lightgaussian}
& \cellsnd{89.29} & 61.38 & \cellbest{67.61} & \cellbest{50.61} & 86.44 & 62.99 & \cellsnd{72.73} & 52.84 & \cellsnd{79.02}\lgsdrop{2.26} & \textcolor{gray}{81.28} & 56.96\lgsdrop{2.52} & \textcolor{gray}{59.48} \\
PUP 3D-GS~\cite{hanson2025pup}
& \cellsnd{89.29} & \cellsnd{61.53} & \cellbest{67.61} & 49.35 & \cellsnd{89.83} & \cellsnd{64.23} & 68.18 & \cellbest{54.40} & 78.73\lgsdrop{2.55} & \textcolor{gray}{81.28} & \cellsnd{57.38}\lgsdrop{2.10} & \textcolor{gray}{59.48} \\
\cmidrule(lr){1-13}
\textbf{Ours}
& \cellbest{91.07} & \cellbest{63.01} & \cellsnd{66.20} & \cellsnd{50.55} & \cellsnd{89.83} & \cellbest{66.02} & \cellbest{81.82} & \cellsnd{54.21} & \cellbest{82.23}\lgsdropmin{0.07} & \textcolor{gray}{82.30} & \cellbest{58.45}\lgsdropmin{1.03} & \textcolor{gray}{59.48} \\
\bottomrule
\end{tabularx}

\end{table*}

\section{Experiments}

\subsection{Experiment Details}

\begin{figure*}[t]
  \centering
  \includegraphics[width=\textwidth]{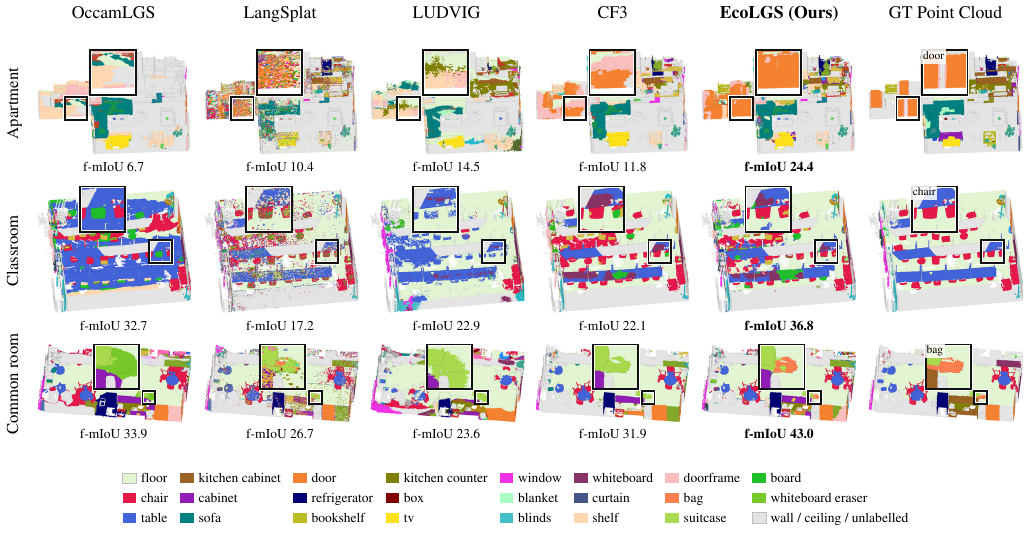}\\[0.3em]
  \includegraphics[width=\textwidth]{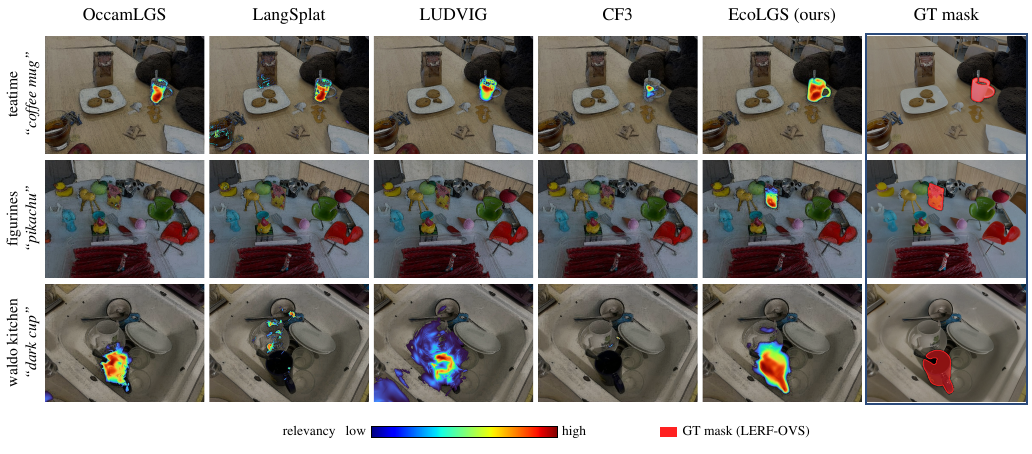}
  \caption{\textbf{Qualitative comparison under sparse Gaussian budgets.}
  \emph{Top:} 3D open-vocabulary segmentation on ScanNet++ validation
  scenes at 10\% budget. Every panel shows GT point cloud, coloured by the predicted class label from each method.
  \emph{Bottom:} text-query relevancy maps on LERF scenes at a 10\% budget, computed between each text query and the rendered language features of each method.}
  \label{fig:vis_sn_lerf}
\end{figure*}
\noindent\textbf{Evaluation setting.}
We study sparse semantic understanding in budget-controlled open-vocabulary scene understanding tasks. Our evaluation spans 24 scenes: 10 ScanNet++ validation scenes~\cite{yeshwanth2023scannet++}, 10 ScanNet scenes using the ScanNet200 taxonomy~\cite{dai2017scannet}, and four object-centric LERF-OVS scenes~\cite{kerr2023lerf}, in customized budget level. These settings test whether a compact representation retains both scene-scale categories and fine-grained language-driven object localization.

\noindent\textbf{Budget protocol.}
On ScanNet++ and ScanNet200, we compare LGS methods at the nominal 10\%, 50\%, and 100\% Gaussian budgets in Table~\ref{tab:main_3d}. On LERF-OVS, we evaluate text-driven localization at a matched 10\% Gaussian budget.

\subsection{Datasets}
\label{sec:datasets}
\noindent\textbf{ScanNet++ and ScanNet200.}
We evaluate scene-level 2D and 3D open-vocabulary understanding on ScanNet++~\cite{yeshwanth2023scannet++} and ScanNet200~\cite{dai2017scannet}. Our benchmark includes ten scenes from each dataset, covering diverse indoor environments and semantic categories. These datasets allow us to systematically examine semantic preservation under controlled Gaussian budgets.
\noindent\textbf{LERF-OVS.}
We further evaluate fine-grained open-vocabulary understanding on four LERF-OVS scenes~\cite{kerr2023lerf}. The dataset provides text queries and object-level annotations for evaluating language-driven localization and segmentation, complementing the scene-level evaluation with fine-grained semantic understanding.
\noindent\textbf{Downstream Application Benchmarks.}
To evaluate the generality of EcoLGS beyond open-vocabulary segmentation, we extend our experiments to three downstream applications. For scene graph generation, we use 3DSSG~\cite{wald2020learning} to evaluate object recognition and relational reasoning. For 3D vision-language reasoning, we follow the GaussianVLM evaluation protocol~\cite{halacheva2025gaussianvlm}, covering question answering~\cite{azuma2022scanqa,hong20233dllm}, captioning, and embodied reasoning benchmarks. Finally, we evaluate feed-forward 3DGS encoders, including Chorus~\cite{li2025chorus} and SceneSplat~\cite{li2025scenesplat}, on ScanNet++ to investigate their robustness to sparse Gaussian inputs.
\subsection{Open-Vocabulary Understanding}
\noindent\textbf{Metrics.}
For 3D scene understanding, we report foreground mean class accuracy (f-mAcc) and mean intersection-over-union (f-mIoU). Rendered 2D predictions use mean class accuracy (mAcc) and mIoU; LERF-OVS also reports text-query localization accuracy.

\noindent\textbf{Scene-scale robustness.}
Table~\ref{tab:main_3d} distinguishes preserving Gaussian count from preserving useful semantic evidence. Several LGS methods that perform well with dense representations degrade sharply as the budget shrinks; EcoLGS retains substantially stronger foreground segmentation in both 3D and rendered 2D. On ScanNet++, EcoLGS leads the next-best 10\% result by 5.4 f-mIoU points, and persists on ScanNet200 with its larger semantic label set. As budgets decrease, the gap widens. This pattern highlights the importance of selecting representative support when few primitives can carry scene semantics.

\noindent\textbf{Fine-grained object grounding.}
Table~\ref{tab:lerf_omega_2d} tests the same question for text-conditioned localization and segmentation of smaller objects. Reducing the budget tenfold costs EcoLGS only 1.03 mIoU with no loss in localization accuracy, while other LGS methods lose at least 5.49 Acc and 12.10 mIoU. Its advantage is most visible in retaining fine-grained object regions, where aggressive sparsification can otherwise erase useful evidence. With Position-fixed Geometry Refinement and training-free feature lifting, EcoLGS approaches the dense reference in both metrics.

\noindent\textbf{Qualitative results.}
Figure~\ref{fig:vis_sn_lerf} compares 3D open-vocabulary segmentation and text-query visualization at a matched 10\% Gaussian budget. On ScanNet++, EcoLGS preserves more accurate object categories and spatially coherent predictions, with clearer boundaries between neighboring semantic regions. On LERF-OVS, its relevancy maps respond more precisely to the queried objects, highlighting the correct regions with sharper boundaries and less activation on unrelated surfaces. Results illustrate how informative sparse Gaussian benefits both scene-level semantic classification and fine-grained language grounding.

\subsection{Ablation Study}
We conduct ablation on importance sampling and geometry refinement on four LERF-OVS scenes at a fixed 10\% budget (Table~\ref{tab:ablation_lerf}). Holding subsequent refinement and lifting constant, the full importance score outperforms farthest-point and spatial-random selection, while removing individual components affects localization and segmentation differently. Higher-order SH energy contributes especially to segmentation accuracy, consistent with its role as a multi-view information aggregator. Removing Position-fixed Geometry Refinement also reduces semantic performance at the same Gaussian count. The two design elements are therefore complementary: selection gives informative gaussian candidates, and refinement adapts the gaussian candidates to fine-grained geometry.

\vspace{5pt}
\begin{table}
\caption{\textbf{Ablation} on LERF-OVS (four scenes, VGGT-Omega geometry, 10\,\% budget; 2D localization Acc\,/\,segmentation mIoU in \%, matched SigLIP2-768 evaluator). Each block varies \emph{one} factor of the full method \colorbox{ours}{(ours)}: importance sampling $\rightarrow$ position-fixed geometry refinement $\rightarrow$ training-free semantic lifting. Best per column in \textbf{bold}.} \label{tab:ablation_lerf}
\setlength{\tabcolsep}{2.5pt}
\resizebox{\columnwidth}{!}{%
\begin{tabular}{@{}ll cc cc cc cc cc@{}}
\toprule
&& \multicolumn{2}{c}{\textit{figurines}} & \multicolumn{2}{c}{\textit{ramen}}
 & \multicolumn{2}{c}{\textit{teatime}} & \multicolumn{2}{c}{\textit{waldo kitchen}}
 & \multicolumn{2}{c}{Average} \\
\cmidrule(lr){3-4}\cmidrule(lr){5-6}\cmidrule(lr){7-8}\cmidrule(lr){9-10}\cmidrule(l){11-12}
&& Acc & mIoU & Acc & mIoU & Acc & mIoU & Acc & mIoU & Acc & mIoU \\
\midrule
\rowcolor{ours}
\multicolumn{2}{@{}l}{\textbf{Full method (ours)}}
&\textbf{91.07} & 63.01 & 66.20 & 50.55 & 89.83 & 66.02 & \textbf{81.82} & \textbf{54.21} & \textbf{82.23} & \textbf{58.45} \\
\midrule
\multicolumn{12}{@{}l}{\textit{(a) Importance sampling}\hfill\scriptsize refinement + lift fixed}\\
& FPS sample & 62.50 & 25.64 & 67.61 & 44.94 & 72.88 & 33.07 & 77.27 & 53.78 & 70.06 & 39.36 \\
& spatial random sample & 51.79 & 20.26 & 66.20 & 43.07 & 67.80 & 31.23 & 77.27 & 52.67 & 65.77 & 36.81 \\
& w/o opacity & 89.29 & 61.34 & 66.20 & 50.11 & \textbf{91.53} & 64.31 & 77.27 & 53.64 & 81.07 & 57.35 \\
& w/o relative scale & \textbf{91.07} & 63.14 & \textbf{67.61} & \textbf{50.66} & \textbf{91.53} & 66.08 & 77.27 & 53.11 & 81.87 & 58.25 \\
& w/o anisotropy & \textbf{91.07} & \textbf{63.45} & 67.61 & 50.42 & \textbf{91.53} & \textbf{66.76} & 72.73 & 51.44 & 80.73 & 58.02 \\
& w/o SH energy & 89.29 & 61.48 & 66.20 & 50.84 & 88.14 & 65.59 & 59.09 & 53.50 & 75.68 & 57.85 \\
\midrule
\multicolumn{12}{@{}l}{\textit{(b) Fixed-support RGB optim.}\hfill\scriptsize selection + lift fixed}\\
& w.o. optim & 87.50 & 58.54 & 66.20 & 48.14 & 89.83 & 61.39 & 72.73 & 51.81 & 79.06 & 54.97 \\
\bottomrule
\end{tabular}}

\end{table}

\subsection{Applications}
\label{sec:applications}

\noindent\textbf{3D Scene Graph Generation.}
\label{sec:scene_graph_experiment}
Beyond semantic segmentation, 3D scene graph generation requires understanding objects and their relationships across a scene. We adapted EcoLGS on 3DSSG~\cite{wald2020learning,wald2022learning,wang2021object} with protocols from ~\cite{gu2024conceptgraphs}. As shown in Table~\ref{tab:scene_graph_3DSSG}, retaining only 10\% of Gaussians reduces input storage by $9.7\times$ and accelerates inference by $3.4\times$. Object and predicate recall remain comparable to the dense baseline, while triplet R@50 improves from 56.34 to 58.06 and R@100 from 61.24 to 62.46. These results demonstrate that compact Gaussian representations can retain informative relational structure while substantially reducing computational costs.

\begin{table}[t]
    \centering
    \caption{\textbf{3D vision-language tasks with GaussianVLM.}
    Results span question answering, captioning, and embodied reasoning. Encoder time, storage, and evaluation time are also reported. Best in \textbf{bold}, second best \underline{underlined}.}
    \label{tab:gaussianvlm_compression}
    \scriptsize
    \setlength{\tabcolsep}{1.9pt}   %
    \begin{tabular}{l ccccccc}
    \toprule
    & \multicolumn{2}{c}{QA $\uparrow$}
    & \multicolumn{2}{c}{Captioning $\uparrow$}
    & \multicolumn{3}{c}{Embodied $\uparrow$} \\
    \cmidrule(lr){2-3} \cmidrule(lr){4-5} \cmidrule(lr){6-8}
    & ScanQA & 3D-LLM & Scan2Cap & Nr3D & Desc. & Plan. & Dial. \\
    \midrule
    GaussianVLM~\cite{halacheva2025gaussianvlm} & \underline{29.85} & 27.76 & \underline{59.52} & \underline{48.74} & 64.17 & 57.39 & 69.48 \\
    
    LightGaussian w.VLM~\cite{fan2024lightgaussian} & 29.77 & \underline{27.97} & 58.56 & 47.91 & \textbf{65.08} & \textbf{57.50} & \underline{69.52} \\
    PUP 3D-GS w.VLM~\cite{hanson2025pup} & \textbf{29.89} & \underline{27.97} & 58.82 & 48.13 & \underline{65.02} & 57.39 & 69.50 \\
    \cellcolor{ours}Ours w. VLM~\cite{halacheva2025gaussianvlm} & \cellcolor{ours}\underline{29.85} & \cellcolor{ours}\textbf{28.04} & \cellcolor{ours}\textbf{59.98} & \cellcolor{ours}\textbf{48.93} & \cellcolor{ours}64.25 & \cellcolor{ours}\underline{57.40} & \cellcolor{ours}\textbf{69.61} \\
    \midrule
    \addlinespace[1pt]
    & \multicolumn{2}{c}{Enc. time (s) $\downarrow$}
    & \multicolumn{2}{c}{Storage (MiB) $\downarrow$}
    & \multicolumn{3}{c}{Eval. time (min) $\downarrow$} \\
    \cmidrule(lr){2-3} \cmidrule(lr){4-5} \cmidrule(lr){6-8}
    GaussianVLM & \multicolumn{2}{c}{31.14} & \multicolumn{2}{c}{8.80} & \multicolumn{3}{c}{43.9} \\
    LightGaussian w.VLM~\cite{fan2024lightgaussian} & \multicolumn{2}{c}{\underline{21.41}} & \multicolumn{2}{c}{\textbf{1.13}} & \multicolumn{3}{c}{\textbf{40.3}} \\
    PUP 3D-GS w.VLM~\cite{hanson2025pup} & \multicolumn{2}{c}{\textbf{21.23}} & \multicolumn{2}{c}{\textbf{1.13}} & \multicolumn{3}{c}{\underline{40.8}} \\
    \cellcolor{ours}Ours w. GaussianVLM & \multicolumn{2}{>{\columncolor{ours}}c}{21.74} & \multicolumn{2}{>{\columncolor{ours}}c}{\textbf{1.13}} & \multicolumn{3}{>{\columncolor{ours}}c}{40.9} \\
    \bottomrule
    \end{tabular}
\end{table}

\noindent\textbf{3D Vision-Language Reasoning.}
\label{sec:gaussianvlm_experiment}
3D vision-language reasoning requires integrating global scene context and object relationships for question answering, captioning, and embodied tasks. We adapt EcoLGS with GaussianVLM across these tasks (Table~\ref{tab:gaussianvlm_compression}). EcoLGS reduces Gaussian input storage by $7.8\times$ and accelerates Gaussian encoding by $1.43\times$, while matching or slightly exceeding dense-input performance across all evaluated tasks. Notably, Scan2Cap improves from 59.52 to 59.98, and 3D-LLM QA from 27.76 to 28.04. This suggests that compact Gaussian representations can preserve scene-level information relevant to complex vision-language reasoning, offering potential for scaling to larger scenes.

\begin{table}[ht!]
    \centering
    \caption{\textbf{3D scene graph generation on 3DSSG (269 scenes).}
    Object, predicate, and triplet recall compare the dense reference with compact methods retaining 10\% of the Gaussians. Inference time, storage, and peak RAM are also reported. LightGaussian, PUP 3D-GS, Ours line refer to LightGaussian, PUP 3D-GS, Our method generate scene graphs. Best in \textbf{bold}, second best \underline{underlined}.}
    \label{tab:scene_graph_3DSSG}
    \footnotesize
    \setlength{\tabcolsep}{2pt}
    \begin{tabular}{l cc cc cc}
    \toprule
    & \multicolumn{2}{c}{Object $\uparrow$}
    & \multicolumn{2}{c}{Predicate $\uparrow$}
    & \multicolumn{2}{c}{Triplet $\uparrow$} \\
    \cmidrule(lr){2-3} \cmidrule(lr){4-5} \cmidrule(lr){6-7}
    & R@5 & R@10 & R@3 & R@5 & R@50 & R@100 \\
    \midrule
    Dense SceneGraph & \underline{42.59} & \textbf{47.83} & \textbf{80.98} & \textbf{82.26} & \underline{56.34} & 61.24 \\
    LightGaussian ~\cite{fan2024lightgaussian} & 42.47 & \underline{47.77} & \underline{80.89} & \underline{82.07} & 56.28 & \underline{61.46} \\
    PUP 3D-GS~\cite{hanson2025pup} & 41.89 & 46.91 & 80.09 & 81.28 & 55.39 & 60.72 \\
    \cellcolor{ours}Ours & \cellcolor{ours}\textbf{42.95} & \cellcolor{ours}47.67 & \cellcolor{ours}80.87 & \cellcolor{ours}\underline{82.07} & \cellcolor{ours}\textbf{58.06} & \cellcolor{ours}\textbf{62.46} \\
    \midrule
    \addlinespace[1pt]
    & \multicolumn{2}{c}{Infer. (s) $\downarrow$}
    & \multicolumn{2}{c}{Storage (MiB) $\downarrow$}
    & \multicolumn{2}{c}{Peak RAM (GiB) $\downarrow$} \\
    \cmidrule(lr){2-3} \cmidrule(lr){4-5} \cmidrule(lr){6-7}
    Dense & \multicolumn{2}{c}{116.37} & \multicolumn{2}{c}{45.86} & \multicolumn{2}{c}{1.911} \\
    LightGaussian ~\cite{fan2024lightgaussian} & \multicolumn{2}{c}{\underline{35.40}} & \multicolumn{2}{c}{\textbf{4.74}} & \multicolumn{2}{c}{\underline{1.673}} \\
    PUP 3D-GS~\cite{hanson2025pup} & \multicolumn{2}{c}{36.80} & \multicolumn{2}{c}{\textbf{4.74}} & \multicolumn{2}{c}{\textbf{1.663}} \\
    \cellcolor{ours}Ours & \multicolumn{2}{>{\columncolor{ours}}c}{\textbf{33.83}} & \multicolumn{2}{>{\columncolor{ours}}c}{\textbf{4.74}} & \multicolumn{2}{>{\columncolor{ours}}c}{1.684} \\
    \bottomrule
    \end{tabular}
\end{table}

\noindent\textbf{Feed-Forward 3DGS Scene Encoding.}
\label{sec:feedforward_experiment}
Feed-forward 3DGS encoders~\cite{ma2025shapesplat,ren2026gaussian,li2025scenesplat,li2025chorus} are typically pretrained on synthetic Gaussian scenes and structured LiDAR-derived data, leading to a distribution shift when applied to sparse, low-quality Gaussian representations. As shown in Table~\ref{tab:scannetpp_sampling_3d}, reducing the input budget to 10\% decreases Chorus~\cite{li2025chorus} performance from 63.36/48.29 to 43.54/33.99 in f-mAcc/f-mIoU. We investigate whether EcoLGS can bridge this gap by applying importance scores to select more informative Gaussian subsets from sparse ScanNet++ inputs, while keeping the pretrained Chorus~\cite{li2025chorus} and SceneSplat~\cite{li2025scenesplat} encoders frozen. For 10\% budget of Gaussians, EcoLGS improves Chorus foreground accuracy from 43.54 to 51.89, with further gains observed at higher budgets. SceneSplat also benefits from importance-selected inputs, particularly at intermediate budgets. These results highlight EcoLGS as a simple, training-free input adaptation strategy for existing feed-forward encoders, enabling more efficient processing of sparse Gaussian representations and offering a promising direction for extending 3D scene understanding to larger and more complex environments.

\begin{table}[t]
    \centering
    \caption{\textbf{Efficient feed-forward 3DGS scene understanding on ScanNet++~\cite{yeshwanth2023scannet++}}.EcoLGS preserves informative Gaussian representation, mitigating semantic performance degradation while reducing input size and inference cost in complex scenes.}
    \label{tab:scannetpp_sampling_3d}
    \label{tab:chorus_infer}
    \begingroup
    \setlength{\tabcolsep}{4pt}
    \resizebox{\columnwidth}{!}{%
    \begin{tabular}{l *{3}{c}}
  \toprule
  Methods
  & \multicolumn{3}{c}{f-mAcc / f-mIoU (\%)} \\
  \cmidrule(lr){2-4}
  & 10\% & 50\% & 100\% \\
  \midrule
  Chorus~\cite{li2025chorus}
  & 43.54 / 33.99
  & 54.84 / 30.73
  & \textbf{63.36 / 48.29} \\

  \cellcolor{ours}Ours w. Chorus
  & \cellcolor{ours}\textbf{51.89 / 34.03}
  & \cellcolor{ours}\textbf{59.70 / 37.32}
  & \cellcolor{ours}{60.92 / 37.20} \\
  \midrule
  SceneSplat~\cite{li2025scenesplat}
  & \textbf{42.14} / 25.58
  & 47.08 / 28.73
  & 45.43 / 27.62 \\

  \cellcolor{ours}Ours w. SceneSplat
  & \cellcolor{ours}41.70 / \textbf{25.67}
  & \cellcolor{ours}\textbf{48.01 / 29.66}
  & \cellcolor{ours}\textbf{46.97 / 29.08} \\
  \bottomrule
    \end{tabular}%
    }
    \endgroup

    \vspace{-2em}
  \end{table}

\section{Conclusion}
We introduced EcoLGS to construct compact semantic Gaussian fields under an explicit primitive budget. Its importance sampler retains representative scene evidence, while Position-fixed Geometry Refinement restores coverage before training-free language-feature lifting. Across large indoor scenes and object-centric benchmarks, EcoLGS preserves strong open-vocabulary understanding under aggressive sparsification, with $7.8$--$9.7\times$ less storage than dense representations. The compact support also transfers to scene graph generation, GaussianVLM reasoning, and feed-forward Gaussian encoders, demonstrating its utility beyond per-point segmentation.
\vspace{-1em}
\paragraph{Limitations.}
EcoLGS assumes an existing 3DGS scene and RGB observations as input. The fixed-position refinement component repairs sparse-Gaussian scene coverage but cannot reconstruct regions absent from the input scenes. Extending the approach to dynamic and outdoor environments and learning task-aware selection remain promising directions.

{
    \small
    \bibliographystyle{ieeenat_fullname}
    \bibliography{main}
}

\end{document}